\documentclass[10pt,letterpaper,twocolumn]{article}
\usepackage[margin=0.68in,columnsep=0.27in]{geometry}
\usepackage[T1]{fontenc}
\usepackage{lmodern}
\usepackage{microtype}
\usepackage{amsmath,amsfonts}
\usepackage{graphicx}
\usepackage{booktabs}
\usepackage{multirow}
\usepackage{cite}
\usepackage[font=small,labelfont=bf,labelsep=period,justification=raggedright]{caption}
\usepackage{xcolor}
\definecolor{linkblue}{HTML}{24486A}
\usepackage[colorlinks=true,allcolors=linkblue,pdfusetitle]{hyperref}
\usepackage{placeins}
\usepackage{flushend}
\usepackage{iftex}
\ifPDFTeX
\fi

\title{Kinematics-Enhanced Global Human Motion Capture\texorpdfstring{\\}{ }%
with a Moving Monocular Camera and Sparse Inertial Sensors}
\author{Xueyuan Yang\texorpdfstring{\textsuperscript{1}}{},
Jieya Xue\texorpdfstring{\textsuperscript{2}}{},
Chao Yao\texorpdfstring{\textsuperscript{1,*}}{}, and
Xiaojuan Ban\texorpdfstring{\textsuperscript{1,*}}{}}

\makeatletter
\newcommand{\paperheading}{%
  \begin{center}
    {\fontsize{16.5}{19}\selectfont\bfseries\@title\par}
    \vspace{0.75em}
    {\large\@author\par}
    \vspace{0.35em}
    \textsuperscript{1}University of Science and Technology Beijing, Beijing 100083, China\par
    \textsuperscript{2}School of Artificial Intelligence, University of Chinese Academy of Sciences, Beijing, China\par
    \vspace{0.35em}
    {\small
      \href{mailto:yxy2535287050@gmail.com}{yxy2535287050@gmail.com}
      \enspace\textperiodcentered\enspace
      \href{mailto:xuejieya25@mails.ucas.ac.cn}{xuejieya25@mails.ucas.ac.cn}
      \enspace\textperiodcentered\enspace
      \href{mailto:yaochao@ustb.edu.cn}{yaochao@ustb.edu.cn}
      \enspace\textperiodcentered\enspace
      \href{mailto:banxj@ustb.edu.cn}{banxj@ustb.edu.cn}\par
      \vspace{0.2em}
      \textsuperscript{*}Corresponding authors\par
    }
  \end{center}
  \vspace{0.45em}
  \noindent\hfill
  \begin{minipage}{0.92\textwidth}
    \small
    \noindent\textbf{Abstract.}\enspace Capturing world-grounded 3D human motion with a moving monocular camera and sparse body-worn inertial measurement units (IMUs) combines the complementary strengths of both modalities: visual observations resolve inertial pose ambiguity and drift, whereas inertial measurements constrain body posture under occlusion. However, existing monocular visual--inertial methods either rely on costly offline optimization or remain restricted to camera-frame estimation, leaving them unable to recover global trajectories under free camera motion. We present a visual--inertial framework for joint 3D pose and global trajectory estimation using six IMUs. To bridge these heterogeneous modalities, a kinematics-enhanced graph network incorporates skeletal structure and sensor placement to fuse 2D keypoints with IMU orientations, supplemented by dense image features. For global motion recovery, a trajectory branch integrates camera angular velocity to disentangle camera egomotion from subject motion and enforces foot-ground contact constraints to reconstruct coherent global trajectories. Evaluated on TotalCapture, 3DPW, and EMDB, our framework outperforms representative vision-only, inertial-only, and prior visual--inertial baselines in both camera-frame pose accuracy and world-frame trajectory recovery.
\par
    \vspace{0.4em}
    \noindent\textbf{Keywords.}\enspace Human motion capture, visual--inertial fusion, global trajectory recovery
  \end{minipage}\hfill\null\par
  \vspace{1.2em}
}
\makeatother

\begin{document}
\twocolumn[\paperheading]
\suppressfloats[t]

\section{Introduction}
\begin{figure}[t]
\centering
\includegraphics[width=\linewidth]{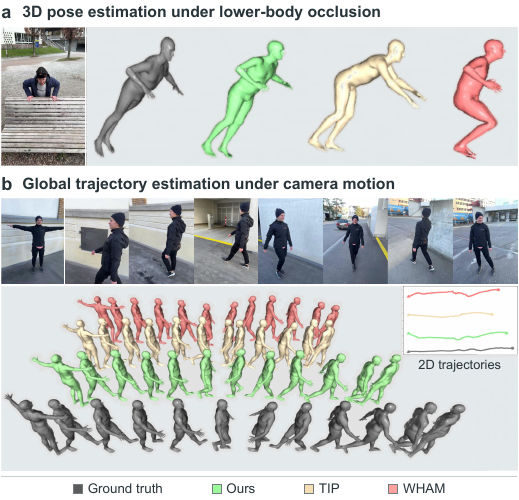}
\caption{Qualitative comparison with monocular WHAM~\cite{shin2024wham} and sparse-IMU TIP~\cite{jiang2022transformer} against ground truth (GT). \textbf{(a)}~Under lower-body occlusion, our estimate aligns closely with GT, whereas both single-modality baselines suffer pose degradation. \textbf{(b)}~Under camera motion, our method recovers more accurate global 3D motion and trajectory estimates than either baseline.}\label{problem}
\end{figure}

Human motion capture---recovering 3D articulated body pose and global trajectories---underpins a wide range of applications, including sports analysis, augmented and mixed reality, animation, and human--computer interaction. Conventional studio systems, such as marker-based or calibrated multi-camera optical setups~\cite{VICON,tu2020voxelpose} and dense full-body inertial suits~\cite{schepers2018xsens}, deliver high accuracy but remain expensive, intrusive, and difficult to deploy outside controlled indoor spaces. Enabling accurate, world-grounded human motion capture in unconstrained everyday environments without cumbersome hardware therefore remains a central goal of the field.

To overcome the hardware barriers of studio capture, recent research has focused on portable single-modality approaches using either a monocular camera or sparse body-worn inertial measurement units (IMUs), yet each faces inherent physical limitations. Monocular vision methods~\cite{sun2021monocular,kocabas2021pare,shin2024wham} are convenient to deploy and infer 3D human pose directly from RGB images or video, yet single-view estimation remains vulnerable to depth ambiguity, visual occlusion, and illumination changes. Moreover, when the camera moves alongside the subject, the observed image motion entangles human movement with camera egomotion; recovering world-frame trajectories therefore requires separating camera motion from subject motion~\cite{yuan2022glamr,ye2023decoupling,shin2024wham}. Conversely, sparse inertial methods~\cite{von2017sparse,yi2021transpose,jiang2022transformer,yi2022physical} typically use six body-worn IMUs to directly measure limb and torso orientations regardless of lighting or occlusion. Without external visual observations, however, sparse inertial capture is under-constrained: distinct postures can produce similar sensor readings, causing pose ambiguity, while error accumulation over time leads to global trajectory drift (Figure~\ref{problem}).

Combining video with wearable IMUs leverages the complementary strengths of both modalities: inertial measurements constrain limb orientations under occlusion, whereas visual observations resolve inertial pose ambiguity and anchor global motion. Multi-view visual--inertial systems~\cite{shin2023markerless,malleson2020real,zhang2020fusing,bao2022fusepose,trumble2017total,gilbert2019fusing} achieve high accuracy but remain confined to multi-camera setups. Monocular visual--inertial methods remove this hardware constraint~\cite{von2018recovering,liang2023hybridcap,pan2023fusing}, yet practical deployment in unconstrained moving-camera scenarios remains limited. Early optimization-based approaches such as VIP~\cite{von2018recovering} support a moving camera but rely on computationally expensive offline optimization. Conversely, recent real-time methods such as HybridCap~\cite{liang2023hybridcap} and RobustCap~\cite{pan2023fusing} are largely restricted to static-camera settings or camera-frame pose estimation, leaving them unable to recover world-frame global trajectories under free camera motion. Moreover, by combining modalities through unstructured concatenation or separate branches and relying mainly on sparse 2D visual cues, these methods underutilize sensor--joint kinematic relationships and dense image context, limiting pose accuracy under occlusion and complex articulations.

To address these limitations, we propose a framework for recovering 3D human pose and world-frame global root trajectories from a moving monocular camera and six body-worn IMUs. After aligning IMU orientations to the camera coordinate frame, a kinematics-enhanced graph network maps each sensor to its corresponding body joints according to sensor placement and fuses them with 2D keypoints over anatomical bone connections and learnable global joint links prior to temporal modeling. A confidence-aware residual branch then refines the spatiotemporal motion features with dense image context to decode camera-frame SMPL~\cite{loper2015smpl} pose, shape, and foot-ground contacts, while preserving a fallback path when dense visual features are unavailable or omitted. For global trajectory estimation, a recurrent trajectory branch combines the camera-frame motion features with camera angular velocity to decouple camera egomotion from subject motion, recovering world-frame root orientation and refining root velocity with predicted foot contacts to reconstruct the global trajectory.

We evaluate camera-frame pose accuracy on 3DPW~\cite{von2018recovering} and TotalCapture~\cite{trumble2017total}, and both local pose and world-frame trajectory accuracy on EMDB~\cite{kaufmann2023emdb}. In summary, our main contributions are threefold:
\begin{itemize}
\item We present a visual--inertial motion capture framework for moving monocular cameras that decouples camera egomotion from subject motion to recover world-frame global trajectories.
\item We introduce a kinematics-enhanced multimodal fusion scheme that integrates 2D keypoints and IMU orientations on a skeletal graph with sensor placement priors and refines the motion representation with dense image features.
\item Extensive experiments on 3DPW, TotalCapture, and EMDB demonstrate that our method consistently outperforms representative vision-only, IMU-only, and prior visual--inertial baselines in both camera-frame pose estimation and world-frame trajectory recovery.
\end{itemize}

\section{Related Work}
\subsection{Inertial-Based Human Motion Capture}
Inertial measurement units (IMUs) measure acceleration, angular velocity, and the ambient magnetic field through accelerometers, gyroscopes, and magnetometers, enabling motion tracking without line-of-sight constraints and with robustness to occlusion and illumination changes. Commercial systems such as Xsens~\cite{schepers2018xsens} achieve high fidelity using 17 body-mounted IMUs, but dense sensor placement is costly and intrusive for everyday use. To reduce user burden, sparse inertial methods reconstruct full-body motion from six IMUs~\cite{von2017sparse,huang2018deep,yi2021transpose,jiang2022transformer,yi2022physical,yi2024physical,xiao2024fast}. SIP~\cite{von2017sparse} formulates sparse tracking via offline optimization, whereas subsequent learning-based methods synthesize large-scale inertial training data from AMASS~\cite{mahmood2019amass} to enable real-time reconstruction, progressing from local pose estimation~\cite{huang2018deep} to joint pose and global translation tracking~\cite{yi2021transpose}.

Reconstructing full-body motion from only six IMUs remains under-constrained: distinct postures can produce similar sensor readings, while temporal error accumulation leads to global trajectory drift. Recent pure-inertial approaches mitigate these issues through improved temporal modeling and physical constraints. PIP~\cite{yi2022physical} introduces a learned RNN initialization strategy to disambiguate initial motion states (such as standing versus sitting) and couples neural prediction with a physics-aware motion optimizer; TIP~\cite{jiang2022transformer} leverages a Transformer conditioned on historical predictions to resolve ambiguous actions; PNP~\cite{yi2024physical} models non-inertial effects in body-frame sensing; and Xiao et al.~\cite{xiao2024fast} incorporate human body shape for fast reconstruction. Nevertheless, without external spatial observations, pure-inertial systems remain susceptible to drift over long sequences.

To further constrain ambiguity and drift, several inertial frameworks incorporate auxiliary non-visual cues: Fusion Poser~\cite{kim2022fusion} introduces head-height measurements from a head tracker, Ultra Inertial Poser~\cite{armani2024ultra} integrates ultra-wideband (UWB) inter-sensor ranging to reduce global drift and jitter, and Yang et al.~\cite{yang2024spatial} leverage textual motion semantics to disambiguate similar inertial readings. However, these auxiliary cues provide only partial geometric or semantic constraints and remain limited in simultaneously resolving full-body pose ambiguity and long-range global drift.

\subsection{Vision-Based Human Motion Capture}
Multi-view optical systems~\cite{VICON,tu2020voxelpose,qiu2019cross} achieve high 3D reconstruction accuracy through multi-camera triangulation, yet their hardware cost and calibration overhead restrict everyday deployment. Monocular methods alleviate these constraints by recovering 3D human motion from a single RGB camera, falling into two main categories by body representation: skeleton-based estimation and parametric mesh recovery. Skeleton-based approaches represent motion as 3D joint positions, either regressing 3D coordinates directly from images~\cite{pavlakos2017coarse,pavlakos2018ordinal} or lifting detected 2D keypoints~\cite{cao2017realtime,toshev2014deeppose,fang2022alphapose} into 3D~\cite{martinez2017simple,pavllo20193d,wehrbein2021probabilistic,zhu2023motionbert,chen20173d,peng2024ktpformer}. Parametric mesh recovery approaches instead estimate statistical body models such as SMPL~\cite{loper2015smpl} to jointly capture articulated joint rotations and body shape, encompassing optimization-based~\cite{bogo2016keep,pavlakos2019expressive}, direct regression~\cite{kanazawa2018end,kocabas2020vibe,choi2021beyond}, and hybrid fitting-in-the-loop paradigms~\cite{kolotouros2019learning}.

Despite this progress, estimating 3D human motion from a single viewpoint remains fundamentally challenged by visual occlusion and depth ambiguity. To mitigate these issues, ROMP~\cite{sun2021monocular} and PARE~\cite{kocabas2021pare} introduce collision-aware representations and part-guided attention for occlusion handling, GLAMR~\cite{yuan2022glamr} employs a conditional variational autoencoder (CVAE)~\cite{sohn2015learning} to infill occluded poses from visible frames, and CycleAdapt~\cite{nam2023cyclic} applies cyclic test-time adaptation with a 3D motion denoising prior to alleviate depth ambiguity. Furthermore, because camera-frame methods entangle human movement with camera egomotion under a moving camera, recent monocular video approaches pursue world-frame global trajectory recovery, either by predicting global motion directly~\cite{yuan2022glamr,sun2023trace} or by incorporating SLAM-based camera motion cues via offline optimization~\cite{ye2023decoupling,kocabas2024pace} or online regression~\cite{shin2024wham}. Nonetheless, relying solely on visual observations leaves pose and trajectory estimates vulnerable to severe occlusion, depth ambiguity, and lighting variations.

\subsection{Visual--Inertial Human Motion Capture}
Fusing visual and inertial observations exploits the complementary strengths of both modalities. Multi-view visual--inertial systems~\cite{shin2023markerless,malleson2020real,zhang2020fusing,bao2022fusepose,trumble2017total,gilbert2019fusing} achieve high pose accuracy, yet calibrated multi-camera setups remain impractical for everyday capture. To reduce hardware requirements, monocular visual--inertial methods pair a single RGB camera with wearable IMUs~\cite{von2018recovering,kaichi2020resolving,liang2023hybridcap,pan2023fusing,liu20243d}.

Early monocular approaches such as VIP~\cite{von2018recovering} and Kaichi et al.~\cite{kaichi2020resolving} formulate pose estimation as energy minimization over visual and inertial constraints; while VIP supports a moving camera, offline iterative optimization incurs high computational cost. Subsequent real-time and learning-based methods improve efficiency through neural architectures: HybridCap~\cite{liang2023hybridcap} combines hierarchical multi-stage inference with hybrid optimization using four IMUs, Liu et al.~\cite{liu20243d} process a single image and an IMU sequence with separate feature streams followed by fusion, and RobustCap~\cite{pan2023fusing} introduces a dual-coordinate strategy with hidden-state feedback to maintain tracking even when visual observations are degraded or unavailable.

Our work differs from prior monocular visual--inertial methods in three respects. First, unlike offline moving-camera optimization~\cite{von2018recovering} or real-time approaches restricted to static-camera or camera-frame estimation~\cite{liang2023hybridcap,pan2023fusing,liu20243d}, our framework targets online world-frame global trajectory recovery under a moving monocular camera. Second, because 2D visual keypoints (image-plane joint coordinates) and body-worn IMU orientations (3D limb rotations) are inherently heterogeneous, prior methods typically combine them via direct feature concatenation or dual-stream late fusion; in contrast, we explicitly account for physical sensor placement and skeletal kinematics to fuse both modalities early on a kinematics-enhanced graph. Finally, whereas existing methods often rely primarily on sparse 2D keypoints as visual input, we additionally integrate dense image features to refine the fused motion representation.

\section{Method}
\subsection{Problem Formulation and Overview}
\begin{figure*}[tp]
\centering
\includegraphics[width=\linewidth]{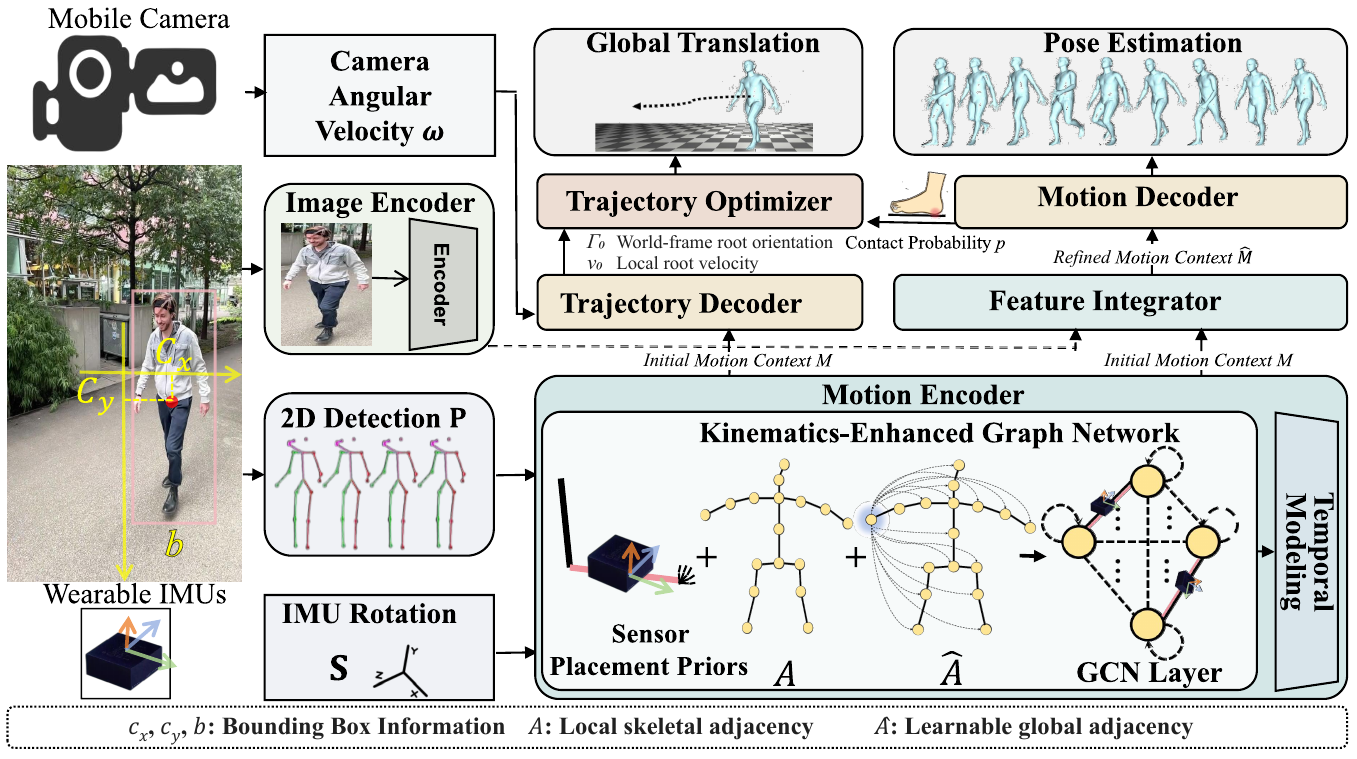}
\caption{Overview of our framework. Given moving-camera video, six body-worn IMUs, and camera angular velocity, the motion encoder fuses 2D keypoints and IMU orientations via a Kinematics-Enhanced Graph Network with anatomical and sensor-placement priors. Dense image features then refine the motion features for camera-frame SMPL pose and foot-contact estimation, while the trajectory branch combines the encoded motion features with camera angular velocity and refines global trajectories using the predicted foot contacts.}\label{net}
\end{figure*}

We consider a sequence of \(T\) RGB frames captured by a moving monocular camera alongside six body-worn IMUs mounted on the pelvis, wrists, knees, and head. At each frame \(t \in \{1,\ldots,T\}\), the IMUs provide camera-frame orientations \(S^t = \{R_k^t\}_{k=1}^{6}\) (\(R_k^t \in \mathrm{SO}(3)\)), forming \(S \in \mathbb{R}^{T \times 6 \times 3 \times 3}\). From the video stream, we extract \(N\) 2D keypoints \(P^t = \{(u_j^t, v_j^t, c_j^t)\}_{j=1}^{N}\) (pixel coordinates and detection confidences, stacked as \(P \in \mathbb{R}^{T \times N \times 3}\)) using MediaPipe~\cite{lugaresi2019mediapipe}, bounding-box center and scale parameters \(B^t = (c_x^t, c_y^t, b^t)\) (\(B \in \mathbb{R}^{T \times 3}\)), dense image features \(I^t\) encoded from the cropped RGB region by a pre-trained image encoder~\cite{goel2023humans}, and camera angular velocity \(\omega^t \in \mathbb{R}^{3}\) (\(\omega \in \mathbb{R}^{T \times 3}\)). Given \(\{P^t, B^t, S^t, I^t, \omega^t\}_{t=1}^{T}\), our goal is to estimate camera-frame SMPL~\cite{loper2015smpl} pose and shape parameters \(\Theta = \{\theta^t\}_{t=1}^{T} \in \mathbb{R}^{T \times 72}\) and \(\beta = \{\beta^t\}_{t=1}^{T} \in \mathbb{R}^{T \times 10}\), together with world-frame body-root orientations \(\Gamma = \{\Gamma^t\}_{t=1}^{T} \in \mathbb{R}^{T \times 3 \times 3}\) and translations \(\tau = \{\tau^t\}_{t=1}^{T} \in \mathbb{R}^{T \times 3}\).

As illustrated in Figure~\ref{net}, the framework comprises a shared motion encoder followed by two decoding branches for local pose and global trajectory estimation. First, the motion encoder fuses camera-frame IMU orientations \(S\) and 2D keypoints \(P\) early via a Kinematics-Enhanced Graph Network incorporating sensor placement and anatomical priors, and applies temporal modeling to obtain camera-frame spatiotemporal motion features \(\{M^t\}_{t=1}^{T}\). Next, in the pose branch, dense image features \(\{I^t\}_{t=1}^{T}\) refine \(\{M^t\}_{t=1}^{T}\) into \(\{\hat{M}^t\}_{t=1}^{T}\), from which a motion decoder regresses camera-frame SMPL parameters \((\theta^t, \beta^t)\) and foot-ground contact probabilities \(p^t \in [0,1]^{4}\). For global motion, the trajectory branch combines \(\{M^t\}_{t=1}^{T}\) with camera angular velocities \(\{\omega^t\}_{t=1}^{T}\) to decouple camera egomotion from subject motion, estimates the initial root orientation in the world frame and the root velocity in the local root frame, and refines them using predicted foot contacts \(p^t\) to reconstruct world-frame global trajectories.

\subsection{Data Preprocessing}
\subsubsection{Image Data Preprocessing}
For each frame, MediaPipe~\cite{lugaresi2019mediapipe} detects 2D keypoints, which define the subject bounding box for image cropping. The cropped region is resized to \(224 \times 224\) pixels and normalized as input to the image encoder. Following CLIFF~\cite{li2022cliff}, we use the full-frame bounding-box center \((c_x, c_y)\) and scale \(b\) to normalize the detected 2D keypoints, which serve as the sparse visual input to the motion encoder.

\subsubsection{Sensor Data Preprocessing}
Visual observations naturally reside in the camera coordinate frame, capturing both the subject's local pose and spatial configuration relative to the camera, whereas raw IMU orientations are measured in a global inertial frame whose axes do not align with a moving camera. To eliminate this coordinate mismatch prior to multimodal fusion, we transform the six body-worn IMU orientations into the camera coordinate frame at each time step using per-frame camera rotations (from virtual or annotated camera extrinsics during training), yielding camera-aligned sensor rotations \(S^t = \{R_k^t\}_{k=1}^{6}\).

\subsection{Network Architecture}
\subsubsection{Image Encoder}
The pre-trained image encoder~\cite{goel2023humans} extracts dense image features \(I^t\) from each cropped bounding box to capture appearance and shape context relevant to 3D human pose. Because visual features can be unreliable under occlusion or degraded imaging conditions, we encode the per-frame 2D keypoint confidence scores \(\{c_j^t\}_{j=1}^{N}\) into a confidence embedding \(C^t\) of matching dimension and add it to \(I^t\):
\begin{equation}
\hat{I}^{t} = I^{t} + C^{t}.
\end{equation}

\subsubsection{Motion Encoder}
The motion encoder performs early frame-level spatial fusion of 2D keypoints and camera-frame IMU orientations, followed by temporal modeling to extract spatiotemporal motion features. It comprises a Kinematics-Enhanced Graph Network, implemented as a graph convolutional network (GCN), and a recurrent temporal modeling module.

\begin{figure}[t]
\centering
\includegraphics[width=\linewidth]{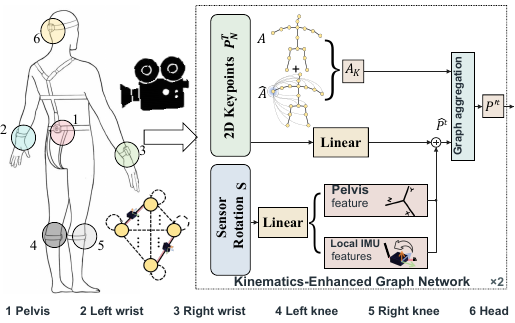}
\caption{Mounting locations of the six body-worn IMUs (left) and architecture of the Kinematics-Enhanced Graph Network (right), which fuses 2D keypoints with IMU orientations using anatomical and sensor-placement priors.}\label{gcn}
\end{figure}

\textbf{Kinematics-Enhanced Graph Network.} Given the 2D keypoint sequence \(P \in \mathbb{R}^{T \times N \times 3}\) (denoted \(P_N^T\) in Figure~\ref{gcn}), each joint \(P_j^t \in \mathbb{R}^{3}\) is treated as a graph node and linearly projected by a learnable matrix \(W \in \mathbb{R}^{3 \times d_m}\) into a feature token \(\bar{P}_j^t \in \mathbb{R}^{d_m}\). To capture both direct kinematic chains and long-range joint dependencies, we combine a binary local skeletal adjacency matrix \(A \in \{0,1\}^{N \times N}\) (encoding physical bone connections) with a learnable global adjacency matrix \(\hat{A} \in \mathbb{R}^{N \times N}\) covering all joint pairs and self-connections into a symmetrized topology matrix:
\begin{equation}
A_K = \frac{(A + \hat{A}) + (A + \hat{A})^{\top}}{2},
\end{equation}
where \((\cdot)^{\top}\) denotes matrix transposition.

We linearly project the six camera-frame IMU orientations into the \(d_m\)-dimensional joint feature space. The pelvis IMU contributes a global body-root orientation feature \(\mathbf{s}_{\mathrm{pelvis}}^t\) to every joint, while each of the remaining five IMUs contributes its feature \(\mathbf{s}_k^t\) to both endpoints of its mounted bone. With \(\mathcal{K}(j)\) denoting the local IMUs assigned to joint \(j\), node feature injection and graph aggregation are computed as
\begin{equation}
\hat{P}_j^t = \bar{P}_j^t + \mathbf{s}_{\mathrm{pelvis}}^t + \sum_{k \in \mathcal{K}(j)} \mathbf{s}_k^t,
\qquad P'^{\,t} = A_K \hat{P}^t,
\end{equation}
where \(\hat{P}^t \in \mathbb{R}^{N \times d_m}\) stacks \(\{\hat{P}_j^t\}_{j=1}^{N}\) across all \(N\) joints.

\textbf{Temporal Modeling.} To capture sequential motion dynamics while supporting online inference, a unidirectional recurrent neural network (RNN, implemented with GRUs) processes the per-frame graph outputs \(\{P'^{\,t}\}_{t=1}^{T}\) along the temporal dimension to produce camera-frame spatiotemporal motion features \(\{M^t\}_{t=1}^{T}\). Following TransPose~\cite{yi2021transpose}, the motion encoder also regresses intermediate 3D keypoints \(\{x_{\mathrm{3D}}^t\}_{t=1}^{T}\) for auxiliary supervision during training.

\subsubsection{Feature Integrator}
Although the motion encoder captures temporal dynamics and skeletal kinematics from 2D keypoints and six body-worn IMUs, these sparse inputs omit pixel-level visual context---such as body shape, limb silhouettes, and subtle local articulation---present in RGB frames. To enrich the human motion representation, we fuse the dense image features \(\hat{I}^{t}\) with the spatiotemporal motion features \(M^{t}\) extracted by the motion encoder through a residual connection:
\begin{equation}
\hat{M}^{t} = M^{t} + F_l\!\left(\mathrm{concat}(M^{t}, \hat{I}^{t})\right),
\end{equation}
where \(F_l(\cdot)\) denotes a learnable projection network. This residual formulation incrementally injects image-aligned visual details on top of \(M^{t}\) and allows the visual branch to be bypassed (\(\hat{M}^{t} = M^{t}\)) when dense image features are unavailable or omitted for faster inference.

\subsubsection{Motion Decoder}
The motion decoder employs an RNN to process the refined motion features \(\{\hat{M}^{t}\}_{t=1}^{T}\) along the temporal dimension and regress camera-frame SMPL pose parameters \(\theta^{t}\), shape parameters \(\beta^{t}\), and foot-ground contact probabilities \(p^{t} \in [0,1]^{4}\) corresponding to the toes and heels of the left and right feet.

\subsubsection{Trajectory Decoder}
The trajectory decoder estimates initial global root motion in the world coordinate system by predicting the world-frame root orientation \(\Gamma_0^{t}\) and local (egocentric) root velocity \(v_0^{t}\). Because the motion features \(M^{t}\) from the motion encoder reside in the camera coordinate frame, they cannot alone distinguish human movement from camera motion when the camera moves. Inspired by recent moving-camera motion estimation~\cite{shin2024wham}, we compute the camera angular velocity \(\omega^{t} \in \mathbb{R}^{3}\) from the relative camera rotations between consecutive frames, concatenate \(\omega^{t}\) with \(M^{t}\), and feed the sequence into an RNN to obtain the initial estimates \((\Gamma_0^{t}, v_0^{t})\). The corresponding initial root velocity in the world coordinate system is given by \(\hat{v}_0^{t} = \Gamma_0^{t} v_0^{t}\).

\subsubsection{Trajectory Optimizer}
To suppress foot sliding during global trajectory reconstruction, we combine a contact-guided zero-velocity update (ZUPT) with a foot-sliding loss during training, as detailed below. ZUPT is based on the physical assumption that supporting feet in ground contact remain stationary between consecutive frames. We first obtain world-frame pose parameters \(\theta_{\mathrm{world}}^{t}\) by replacing the camera-frame root orientation in \(\theta^{t}\) with \(\Gamma_0^{t}\), and compute the root-relative toe and heel positions via forward kinematics \(\mathrm{FK}(\theta_{\mathrm{world}}^{t}, l)\), where \(l\) denotes the subject's leg lengths. Combining consecutive position differences with the initial world-frame root velocity yields the world-frame foot velocities:
\begin{equation}
\hat{v}_{\mathrm{feet}}^{t} = \mathrm{FK}(\theta_{\mathrm{world}}^{t}, l) - \mathrm{FK}(\theta_{\mathrm{world}}^{t-1}, l) + \hat{v}_0^{t}.
\end{equation}

Using the predicted foot-ground contact probabilities \(p^{t}\), we compute the per-frame average velocity \(\bar{v}_{\mathrm{feet}}^{t}\) of the contacting foot points, subtract it from \(\hat{v}_0^{t}\), and transform the corrected velocity back into the local root frame:
\begin{equation}
\tilde{v}^{t} = (\Gamma_0^{t})^{\top}\!\left(\hat{v}_0^{t} - \bar{v}_{\mathrm{feet}}^{t}\right).
\end{equation}
The corrected velocity \(\tilde{v}^{t}\) is then concatenated with \(M^{t}\) and \(\omega^{t}\) and passed through a second RNN to produce the refined world-frame root orientations \(\Gamma^{t}\) and local root velocities \(v^{t}\). Finally, world-frame root translations are recovered by temporal rollout:
\begin{equation}
\tau^{t} = \sum_{i=2}^{t} \Gamma^{i} v^{i},
\end{equation}
initialized at \(\tau^{1} = \mathbf{0}\).

\subsection{Training}
\textbf{Training Data.} Large-scale datasets providing synchronized moving-camera video and body-worn IMU recordings remain scarce; we therefore adopt a two-stage training strategy using synthesized multimodal observations. In the first stage, we train on AMASS~\cite{mahmood2019amass} using virtual cameras along with synthetic 2D keypoints and IMU orientations; to expose the model to moving-camera motion, dynamic cameras are sampled with 80\% probability and static cameras with 20\% probability. In the second stage, we add real video datasets---the 3DPW training split~\cite{von2018recovering}, Human3.6M~\cite{ionescu2013human3}, MPI-INF-3DHP~\cite{mehta2017monocular}, and InstaVariety~\cite{kanazawa2019learning}---with synthetic IMU orientations. For the latter three datasets, which lack ground-truth SMPL annotations, we use NeuralAnnot~\cite{moon2022neuralannot} to generate pseudo-SMPL poses solely for IMU synthesis, excluding them from loss supervision.

\begin{table*}[tp]
\centering
\small
\caption{Camera-frame pose accuracy on 3DPW and TotalCapture. On 3DPW, WHAM is evaluated using the same MediaPipe keypoints and image features as our method. All errors are in mm. Bold denotes the lowest error.}
\label{table_pose}
\begin{tabular*}{\linewidth}{@{\extracolsep{\fill}}lcccccc@{}}
\toprule
\multirow{2}{*}{\textbf{Method}} &
\multicolumn{3}{c}{\textbf{3DPW}} & \multicolumn{3}{c}{\textbf{TotalCapture}} \\
\cmidrule(lr){2-4}\cmidrule(lr){5-7}
& MPJPE & PA-MPJPE & PVE & MPJPE & PA-MPJPE & PVE \\
\midrule
ROMP       & 91.30 & 54.90 & 108.30 & --     & --     & --     \\
PARE       & 82.00 & 50.90 &  97.90 & 100.28 & 45.22 & 122.51 \\
WHAM       &  88.21 & 51.54 & 118.07 &  58.30 & 30.80 &  74.90 \\
TIP        & 82.50 & 58.20 & 109.90 &  69.30 & 35.70 &  88.90 \\
PIP        & 78.00 & 49.80 & 100.00 &  49.10 & 34.60 &  66.00 \\
HybridCap  & 72.10 &   --   &   --    &   --    &   --   &   --    \\
VIP        &   --   &   --   &   --    &   --    & 39.60 &   --    \\
RobustCap  & 55.00 & 38.90 &  71.80 &  52.00 & 33.60 &  64.60 \\
\midrule
Ours       & \textbf{48.32} & \textbf{34.19} & \textbf{62.06}
           & \textbf{44.48} & \textbf{28.13} & \textbf{56.90} \\
\bottomrule
\end{tabular*}
\end{table*}

\textbf{Loss Function.}
The training objective consists of a pose regression loss and a trajectory regression loss. Ground-truth quantities are denoted with a superscript asterisk ($*$).

\textbf{Pose Loss.} When ground-truth SMPL parameters \((\theta^{*t}, \beta^{*t})\) and mesh vertices \(V^{*t}\) are available, we supervise the predicted parameters and mesh as
\begin{equation}
\begin{aligned}
L_{\mathrm{smpl}} &= \sum_{t=1}^{T} \left(\lambda_{\theta} \left\|\theta^{t} - \theta^{*t}\right\|_{2} + \lambda_{\beta} \left\|\beta^{t} - \beta^{*t}\right\|_{2} \right), \\
L_{\mathrm{verts}} &= \sum_{t=1}^{T} \lambda_{\mathrm{verts}} \left\|V^{t} - V^{*t}\right\|_{1}.
\end{aligned}
\end{equation}
Before computing \(L_{\mathrm{verts}}\), we center each mesh by subtracting its mean vertex position.
When 3D keypoint annotations \(x_{\mathrm{3D}}^{*t}\) are available, we supervise both the intermediate keypoints \(x_{\mathrm{3D}}^{t}\) from the motion encoder and the keypoints \(\bar{x}_{\mathrm{3D}}^{t}\) derived from the predicted SMPL pose:
\begin{equation}
L_{\mathrm{3D}} = \sum_{t=1}^{T} \lambda_{\mathrm{3D}} \left( \left\|x_{\mathrm{3D}}^{t} - x_{\mathrm{3D}}^{*t}\right\|_{2} + \left\|\bar{x}_{\mathrm{3D}}^{t} - x_{\mathrm{3D}}^{*t}\right\|_{2} \right).
\end{equation}
For 2D keypoint supervision, we adopt full-frame projection~\cite{li2022cliff} when complete images are available and standard weak-perspective projection for InstaVariety, where full images are unavailable:
\begin{equation}
L_{\mathrm{2D}} = \sum_{t=1}^{T} \lambda_{\mathrm{2D}} \left\| \Pi(\bar{x}_{\mathrm{3D}}^{t}) - x_{\mathrm{2D}}^{*t} \right\|_{2},
\end{equation}
where \(\Pi(\cdot)\) denotes the camera projection operator.

\textbf{Trajectory Loss.} The trajectory loss supervises both human global motion and camera motion. When annotations are available, we supervise foot-ground contact probabilities \(p^{t}\), world-frame root orientations \(\Gamma^{t}\), and multi-scale root velocities \(v^{t}\):
\begin{align}
L_{\mathrm{contact}} &= \frac{\lambda_{\mathrm{contact}}}{|\mathcal{V}|} \sum_{i\in\mathcal{V}} (p_i-p_i^*)^2, \\
L_{\mathrm{ori}} &= \sum_{t=1}^{T} \lambda_{\mathrm{ori}} \left\| \Gamma^{t} - \Gamma^{*t} \right\|_{2}, \\
L_{\mathrm{vel}} &= \lambda_{\mathrm{vel}} \bigl(L_{\mathrm{vel}}(1) + L_{\mathrm{vel}}(3) + L_{\mathrm{vel}}(9) + L_{\mathrm{vel}}(27)\bigr).
\end{align}
Each \(i\in\mathcal{V}\) indexes one labeled foot point in one frame of the mini-batch.
Within each mini-batch, we concatenate the sequences (\(T_{\mathrm{b}}\) frames in total), discard the first \(r=T_{\mathrm{b}}\bmod n\) frames, and divide the remainder into \(K=\lfloor T_{\mathrm{b}}/n\rfloor\) non-overlapping windows of length \(n\), defining
\begin{equation}
L_{\mathrm{vel}}(n) = \frac{1}{3K} \sum_{m=0}^{K-1} \left\| \sum_{t=r+mn+1}^{r+(m+1)n} \left(v^{t} - v^{*t}\right) \right\|_{2}^{2}.
\end{equation}
Both the initial estimates \((\Gamma_0^{t}, v_0^{t})\) from the trajectory decoder and the refined estimates \((\Gamma^{t}, v^{t})\) from the trajectory optimizer are supervised with \(L_{\mathrm{ori}}\) and \(L_{\mathrm{vel}}\).

To penalize foot sliding during training, we mask the predicted world-frame foot velocities \(\hat{v}_{\mathrm{feet}}^{t}\) with the ground-truth contact indicators \(p^{*t}\):
\begin{equation}
L_{\mathrm{fs}} = \frac{\lambda_{\mathrm{fs}}}{4(T-1)}
\sum_{t=2}^{T}\sum_{j=1}^{4}
\mathbf{1}\!\left[p_j^{*t}>0.5\right]
\left\|\hat{v}_{\mathrm{feet},j}^{t}\right\|_{2}.
\end{equation}
Here, \(j\) indexes the left and right heels and toes, and the indicator selects foot points labeled as being in contact with the ground.

For camera motion supervision, combining the predicted camera-frame root orientation \(\Gamma_{c}^{t}\) (from \(\theta^{t}\)) with the refined world-frame root orientation \(\Gamma^{t}\) yields the implied camera rotation
\begin{equation}
R^{t} = \Gamma_{c}^{t} \left(\Gamma^{t}\right)^{\top},
\end{equation}
from which the camera angular velocity \(\hat{\omega}^{t}\) is inferred via relative rotations between consecutive frames. We supervise both camera rotation and angular velocity as
\begin{align}
L_{\mathrm{cam}} &= \sum_{t=1}^{T} \lambda_{\mathrm{cam}} \left\| R^{t} - R^{*t} \right\|_{2}, \\
L_{\omega} &= \sum_{t=2}^{T} \lambda_{\omega} \left\| \hat{\omega}^{t} - \omega^{*t} \right\|_{2}.
\end{align}

The total training loss is the sum of all terms:
\begin{equation}
\begin{aligned}
L_{\mathrm{total}} &= \overbrace{L_{\mathrm{smpl}} + L_{\mathrm{verts}} + L_{\mathrm{3D}} + L_{\mathrm{2D}}}^{\text{Pose Loss}} \\
&\quad + \overbrace{L_{\mathrm{contact}} + L_{\mathrm{ori}} + L_{\mathrm{vel}} + L_{\mathrm{fs}} + L_{\mathrm{cam}} + L_{\omega}}^{\text{Trajectory Loss}}.
\end{aligned}
\end{equation}

\textbf{Implementation Details.} All training and evaluation experiments are conducted using PyTorch~1.11.0 with CUDA~12.2 on a single Intel Xeon Gold 6330 CPU and an NVIDIA GeForce RTX~4090 GPU. We set the input sequence length to \(T = 81\) frames and train with a batch size of 64 using the Adam optimizer~\cite{kingma2014adam} with an initial learning rate of \(1 \times 10^{-5}\). The loss weights are set to \(\lambda_{\theta} = 8\), \(\lambda_{\beta} = 0.004\), \(\lambda_{\mathrm{verts}} = 1\), \(\lambda_{\mathrm{3D}} = 0.4\), \(\lambda_{\mathrm{2D}} = 0.1\), \(\lambda_{\mathrm{contact}} = 0.04\), \(\lambda_{\mathrm{ori}} = 0.4\), \(\lambda_{\mathrm{vel}} = 0.001\), \(\lambda_{\mathrm{fs}} = 0.5\), \(\lambda_{\mathrm{cam}} = 0.04\), and \(\lambda_{\omega} = 0.04\).

\section{Experiments}
\begin{figure*}[t]
\centering 
\includegraphics[width=\linewidth]{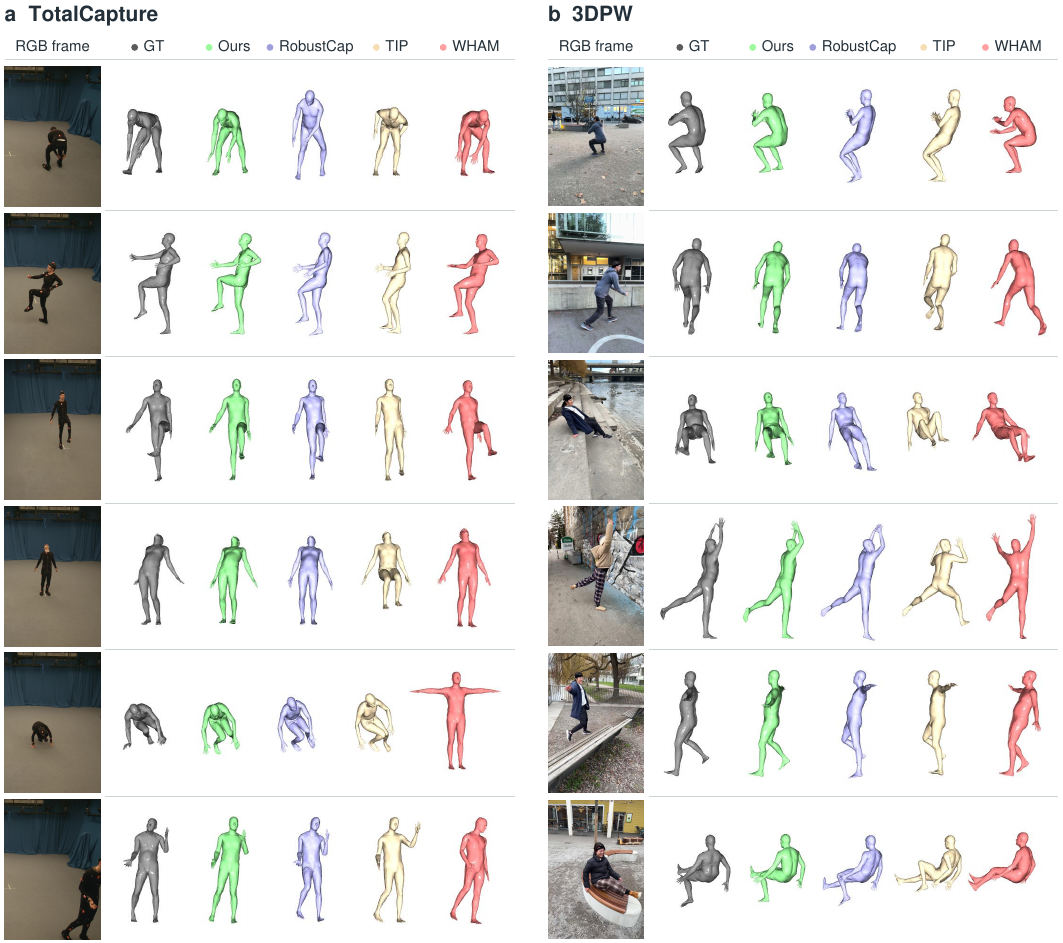}
\caption{Qualitative comparison of camera-frame 3D pose estimation on TotalCapture (left) and 3DPW (right) against ground truth (GT), RobustCap~\cite{pan2023fusing}, TIP~\cite{jiang2022transformer}, and WHAM~\cite{shin2024wham}.}\label{pose_all}
\end{figure*}

\begin{table*}[!t]
\centering
\small
\caption{Pose and trajectory accuracy on EMDB. RTE is reported in \% and all other errors in mm. Bold denotes the lowest error.}
\label{table_tran}
\begin{tabular*}{\linewidth}{@{\extracolsep{\fill}}lcccccccc@{}}
\toprule
\multirow{2}{*}{\textbf{Metric}} &
\multicolumn{4}{c}{\textbf{EMDB1}} & \multicolumn{4}{c}{\textbf{EMDB2}} \\
\cmidrule(lr){2-5}\cmidrule(lr){6-9}
& TIP & WHAM & RobustCap & Ours & TIP & WHAM & RobustCap & Ours \\
\midrule
MPJPE      &  80.42  &  67.43  &  80.62   & \textbf{57.61}  
           &  63.14  &  50.77  &  64.23   & \textbf{43.17} \\

PA-MPJPE   &  62.53  &  43.09  &  58.14   & \textbf{40.67}  
           &  52.21  &  34.19  &  51.34   & \textbf{31.46} \\

PVE        & 109.76  &  94.96  & 103.47   & \textbf{75.27}  
           &  82.27  &  70.32  &  80.91   & \textbf{54.97} \\

WA-MPJPE   & 213.39  & 191.57  &   --      & \textbf{172.54} 
           & 200.32  & 149.30  &   --      & \textbf{145.35} \\

W-MPJPE    & 412.80  & 384.94  &   --      & \textbf{339.21} 
           & 514.11  & 385.07  &   --      & \textbf{359.76} \\

RTE        &   4.11  &   3.57  &   --      & \textbf{3.33}  
           &   4.59  &   4.63  &   --      & \textbf{3.94} \\
\bottomrule
\end{tabular*}
\end{table*}

\begin{figure*}[!t]
\centering
\includegraphics[width=\textwidth]{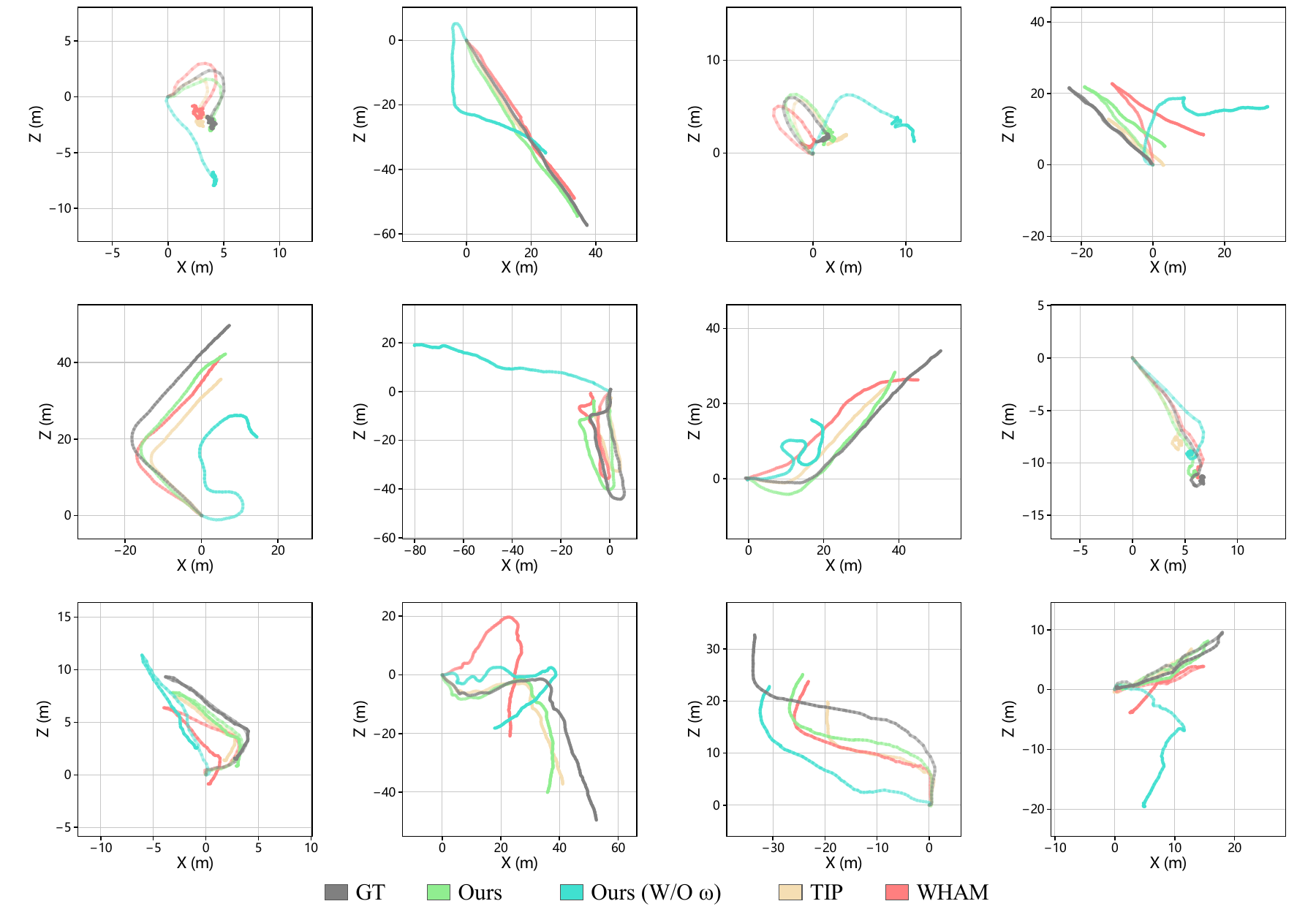}
\caption{Ground-plane ($XZ$) trajectories on twelve EMDB sequences, comparing ground truth (GT), WHAM, TIP, and our model with and without camera angular velocity ($\omega$).}\label{tran}
\end{figure*}

\begin{figure}[!t]
\centering
\includegraphics[width=\linewidth]{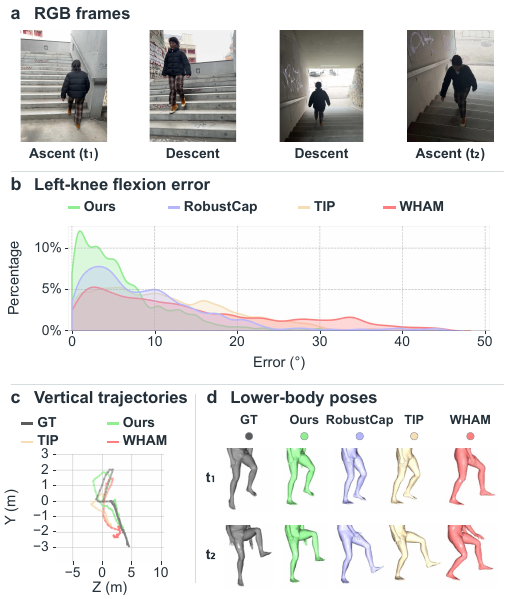}
\caption{Stair ascent and descent. \textbf{(a)}~RGB frames. \textbf{(b)}~Left-knee flexion error distribution. \textbf{(c)}~Vertical-plane ($YZ$) trajectories. \textbf{(d)}~Lower-body poses at $t_1$ and $t_2$.}\label{up_down_stairs}
\end{figure}

\subsection{Evaluation Metrics}
Following prior work~\cite{pan2023fusing}, we evaluate camera-frame 3D pose accuracy using mean per-joint position error (MPJPE), Procrustes-aligned MPJPE (PA-MPJPE), and per-vertex error (PVE), all reported in millimeters (mm).

To evaluate world-frame motion and trajectory accuracy, we adopt the evaluation protocol used in recent global motion estimation methods~\cite{ye2023decoupling,kocabas2024pace,shin2024wham}. Specifically, we partition each sequence into 100-frame segments and compute world-frame MPJPE (in mm) after aligning each predicted segment to the ground truth using either the first two frames (W-MPJPE) or the entire segment (WA-MPJPE). In addition, we assess global trajectory accuracy via the root translation error (RTE), computed after rigidly aligning the full trajectory and expressed as a percentage of the total ground-truth trajectory length.

\subsection{Datasets}
We evaluate our framework on three public benchmarks: TotalCapture~\cite{trumble2017total} and 3DPW~\cite{von2018recovering} for camera-frame 3D pose estimation, and EMDB~\cite{kaufmann2023emdb} for both local pose and world-frame trajectory recovery. For both our method and WHAM~\cite{shin2024wham}, evaluation uses dataset-provided ground-truth camera rotations, from which our framework derives camera-frame IMU alignment and camera angular velocity \(\omega^t\).

\textbf{TotalCapture.} This dataset provides 50 minutes of motion from five subjects (approximately 1.9 million frames), featuring synchronized multi-view video from eight cameras, 13 body-worn IMUs, and Vicon optical ground truth. Following prior work~\cite{yi2021transpose,jiang2022transformer}, first-stage training includes reference motions from the TotalCapture subset of AMASS with synthesized IMU orientations, whereas evaluation uses the real IMU measurements together with monocular video from Camera~1.

\textbf{3DPW.} Recorded with a handheld camera and body-worn IMUs, 3DPW comprises 60 sequences. We evaluate on the official test split using simulated orientations from six virtual IMUs, computed via forward kinematics from the reference SMPL poses.

\textbf{EMDB.} Spanning 81 indoor and outdoor scenes, EMDB contains 58 minutes of motion from 10 participants captured with electromagnetic sensors and iPhones. Following the official EMDB protocol, we evaluate on its two subsets: EMDB1, which contains challenging poses, and EMDB2, which features sequences with substantial global trajectories. EMDB is held out entirely from training for cross-dataset evaluation, using simulated IMU orientations as on 3DPW.

\subsection{3D Local Motion Comparison}
We evaluate camera-frame 3D pose accuracy on 3DPW and TotalCapture against representative baselines spanning three paradigms: vision-based methods (ROMP~\cite{sun2021monocular}, PARE~\cite{kocabas2021pare}, and WHAM~\cite{shin2024wham}), sparse inertial methods (TIP~\cite{jiang2022transformer} and PIP~\cite{yi2022physical}), and monocular visual--inertial methods (VIP~\cite{von2018recovering}, HybridCap~\cite{liang2023hybridcap}, and RobustCap~\cite{pan2023fusing}). Because the implementations of VIP and HybridCap are not publicly available, we report the results published in their respective papers.

\begin{table}[tbp]
\centering
\small
\caption{Pose ablation study on 3DPW and TotalCapture. All errors are in mm. W/O GCN replaces graph fusion with concatenation; W/O I omits dense image features. Bold denotes the lowest error.}
\label{albation}
\setlength{\tabcolsep}{1.2pt}
\newcommand{\metricheading}[1]{\scalebox{0.80}[1]{#1}}
\begin{tabular*}{\linewidth}{@{\extracolsep{\fill}}lrrr@{\hspace{7pt}}rrr@{}}
\toprule
 &
\multicolumn{3}{c}{\textbf{3DPW}} & \multicolumn{3}{c}{\textbf{TotalCapture}} \\
\cmidrule(lr){2-4}\cmidrule(lr){5-7}
\textbf{Variant} & \metricheading{MPJPE} & \metricheading{PA-MPJPE} & \metricheading{PVE} &
          \metricheading{MPJPE} & \metricheading{PA-MPJPE} & \metricheading{PVE} \\
\midrule
Only Visual &103.07 &65.10 &143.92   &117.29 &74.02 &152.85  \\
Only IMU &59.90 &44.55 &79.52  &57.78 &41.49 &75.67  \\
W/O GCN &57.52 &39.61 &75.13  &56.93 &37.08 &74.29 \\
W/O I &54.42 &39.48 &69.05   &47.81 &31.45 &60.66 \\
\midrule
Ours & \textbf{48.32} & \textbf{34.19} & \textbf{62.06}
     & \textbf{44.48} & \textbf{28.13} & \textbf{56.90} \\
\bottomrule
\end{tabular*}
\end{table}

\begin{table*}[tp]
\centering
\small
\caption{Pose and trajectory ablation study on EMDB. RTE is reported in \% and all other errors in mm. W/O GCN replaces graph fusion with concatenation; W/O I omits dense image features; W/O $\omega$ removes camera angular velocity. Bold denotes the lowest error.}
\label{albation_tran}
\begin{tabular*}{\linewidth}{@{\extracolsep{\fill}}lrrrrrr@{}}
\toprule
\multicolumn{7}{@{}l}{\textbf{EMDB1}} \\
\textbf{Variant} & MPJPE & PA-MPJPE & PVE & WA-MPJPE & W-MPJPE & RTE \\
\midrule
Only Visual & 130.30 & 93.10 & 177.60 & 428.80 & 729.00 & 6.70 \\
Only IMU & 76.20 & 56.10 & 97.60 & 198.00 & 406.40 & 4.30 \\
W/O GCN & 62.30 & 43.70 & 80.90 & 182.10 & 365.60 & 3.60 \\
W/O I & 61.40 & 45.60 & 78.10 & 181.40 & 355.40 & 3.50 \\
W/O $\omega$ & \textbf{57.61} & \textbf{40.67} & \textbf{75.27} & 181.50 & 386.00 & 4.50 \\
\midrule
Ours & \textbf{57.61} & \textbf{40.67} & \textbf{75.27} & \textbf{172.54} & \textbf{339.21} & \textbf{3.33} \\
\midrule
\multicolumn{7}{@{}l}{\textbf{EMDB2}} \\
\textbf{Variant} & MPJPE & PA-MPJPE & PVE & WA-MPJPE & W-MPJPE & RTE \\
\midrule
Only Visual & 93.80 & 71.80 & 125.30 & 728.60 & 1376.50 & 15.40 \\
Only IMU & 53.60 & 39.60 & 68.10 & 174.80 & 497.70 & 11.40 \\
W/O GCN & 51.60 & 35.30 & 66.20 & 164.50 & 413.70 & 5.10 \\
W/O I & 45.50 & 34.20 & 57.70 & 162.30 & 406.00 & 4.40 \\
W/O $\omega$ & \textbf{43.17} & \textbf{31.46} & \textbf{54.97} & 166.40 & 457.20 & 10.90 \\
\midrule
Ours & \textbf{43.17} & \textbf{31.46} & \textbf{54.97} & \textbf{145.35} & \textbf{359.76} & \textbf{3.94} \\
\bottomrule
\end{tabular*}
\end{table*}

As summarized in Table~\ref{table_pose}, our framework achieves the lowest errors across all metrics on both benchmarks, outperforming both single-modality and prior visual--inertial baselines. Compared with RobustCap, our method reduces MPJPE from 55.00 to 48.32\,mm on 3DPW and from 52.00 to 44.48\,mm on TotalCapture, with accompanying reductions in PA-MPJPE and PVE. Moreover, the clear gains over both vision-only and IMU-only baselines highlight the complementary benefits of visual--inertial fusion.

Figure~\ref{pose_all} further illustrates the advantages of multimodal fusion across challenging indoor and outdoor scenarios. Vision-only WHAM struggles under severe self-occlusion, crouching postures, and frame-boundary truncation, whereas IMU-only TIP suffers from inertial pose ambiguity on standing and balancing postures. By effectively combining both modalities, our method remains robust in these cases and aligns more closely with ground truth than RobustCap on complex articulations and occluded seated poses.

\subsection{3D Global Motion Comparison}
Table~\ref{table_tran} evaluates camera-frame pose and world-frame trajectory accuracy on EMDB against WHAM~\cite{shin2024wham}, TIP~\cite{jiang2022transformer}, and RobustCap~\cite{pan2023fusing} (local pose only). Our framework achieves the lowest error across all six metrics on both EMDB1 and EMDB2. Relative to WHAM---the strongest overall baseline on EMDB---our method lowers RTE from 3.57\% to 3.33\% on EMDB1 and from 4.63\% to 3.94\% on EMDB2 (also surpassing TIP at 4.59\%), while reducing W-MPJPE by 45.73 and 25.31\,mm, respectively.

Qualitative ground-plane ($XZ$) trajectories in Figure~\ref{tran} corroborate these results: whereas WHAM and TIP accumulate heading and scale drift over extended paths and turns, our full model closely tracks ground truth. Figure~\ref{up_down_stairs} further examines stair ascent and descent under elevation changes and low-light conditions. Our method concentrates left-knee flexion errors near zero (Figure~\ref{up_down_stairs}b), reconstructs the vertical ($YZ$) trajectory with lower drift than TIP and WHAM (Figure~\ref{up_down_stairs}c), and maintains accurate lower-body articulation at both ascent steps where all three baselines degrade (Figure~\ref{up_down_stairs}d).

\subsection{Ablation Studies}
We conduct systematic ablations on 3DPW and TotalCapture (Table~\ref{albation}) as well as EMDB (Table~\ref{albation_tran}) to assess the contribution of each component in our framework.

\textbf{Multimodal Fusion.} Comparing the single-modality variants (\emph{Only Visual} and \emph{Only IMU}) against our full model shows that \emph{Only IMU} outperforms \emph{Only Visual} across all benchmarks, suggesting that body-worn inertial measurements may capture richer direct 3D motion cues than monocular visual inputs alone. Crucially, combining both modalities yields consistent gains over either single-modality baseline across every pose and trajectory metric, demonstrating the core advantage of visual--inertial fusion.

\textbf{Kinematics-Enhanced Graph Fusion.} Replacing the Kinematics-Enhanced Graph Network with direct feature concatenation (\emph{W/O GCN}) increases MPJPE by 9.20\,mm on 3DPW and 12.45\,mm on TotalCapture, and also degrades both local pose and global trajectory accuracy on EMDB. This confirms that explicitly encoding skeletal connectivity and sensor placement is substantially more effective than unstructured concatenation for early cross-modal fusion.

\textbf{Dense Image Features.} Removing the dense image feature branch (\emph{W/O I}) and relying solely on 2D keypoints and IMU orientations raises MPJPE by 6.10\,mm on 3DPW and 3.33\,mm on TotalCapture, and increases errors across all EMDB metrics. These results validate that pixel-level visual context complements sparse geometric and inertial cues to refine the fused motion representation.

\textbf{Camera Angular Velocity.} Omitting camera angular velocity (\emph{W/O $\omega$}) leaves camera-frame pose accuracy unaffected on EMDB, as $\omega$ enters only the trajectory branch. By contrast, world-frame trajectory accuracy degrades sharply---RTE rises from 3.33\% to 4.50\% on EMDB1 and from 3.94\% to 10.90\% on EMDB2---in agreement with the severe trajectory distortion shown in Figure~\ref{tran}, underscoring the necessity of $\omega$ for decoupling camera egomotion from subject motion.

\subsection{Additional Analysis}
\begin{table}[!htbp]
\centering
\small
\caption{Comparison of 2D keypoint detectors on EMDB2. RTE is reported in \% and all other errors in mm. Bold denotes the lowest error.}
\label{2d_extractor}
\begin{tabular*}{\linewidth}{@{\extracolsep{\fill}}lrr@{}}
\toprule
\textbf{Metric} & \textbf{MediaPipe} & \textbf{ViTPose} \\
\midrule
MPJPE & 43.17 & \textbf{37.90} \\
PA-MPJPE & 31.46 & \textbf{27.30} \\
PVE & 54.97 & \textbf{48.60} \\
WA-MPJPE & 145.35 & \textbf{121.90} \\
W-MPJPE & 359.76 & \textbf{300.80} \\
RTE & 3.94 & \textbf{3.50} \\
\bottomrule
\end{tabular*}
\end{table}

\textbf{Impact of 2D Keypoint Detectors.} Table~\ref{2d_extractor} evaluates the impact of the 2D keypoint detector on EMDB2 by comparing MediaPipe~\cite{lugaresi2019mediapipe} with ViTPose~\cite{xu2022vitpose}, where the detected keypoints also define the bounding boxes for dense image feature extraction~\cite{goel2023humans}. Replacing MediaPipe with ViTPose consistently reduces errors across all six metrics, lowering MPJPE from 43.17 to 37.90\,mm and RTE from 3.94\% to 3.50\%. This indicates that our framework directly benefits from stronger 2D front-end detectors, yielding further gains in both local pose and global trajectory accuracy.

\begin{table}[!htbp]
\centering
\small
\caption{Stage-wise and full-pipeline runtime breakdown.}
\label{tab:runtime}
\begin{tabular*}{\linewidth}{@{\extracolsep{\fill}}lrr@{}}
\toprule
\textbf{Stage or configuration} & \textbf{fps} & \textbf{ms/frame} \\
\midrule
2D keypoint detection & 31.06 & 32.20 \\
Image feature extraction & 62.83 & 15.91 \\
Remaining stages & 1315.00 & 0.76 \\
\midrule
Without image features & 30.33 & 32.96 \\
Full pipeline & 20.46 & 48.87 \\
\bottomrule
\end{tabular*}
\end{table}

\textbf{Runtime Analysis.} Table~\ref{tab:runtime} reports the stage-wise runtime on an Intel Xeon Gold 6330 CPU and an NVIDIA GeForce RTX 4090 GPU given per-frame camera rotations. The full pipeline operates at 20.46\,fps (48.87\,ms/frame), dominated by CPU-based 2D keypoint detection (32.20\,ms) and dense image feature extraction (15.91\,ms), whereas all remaining network stages require only 0.76\,ms/frame (1315\,fps). Bypassing dense image feature extraction via the residual fallback path raises throughput to 30.33\,fps (32.96\,ms/frame), enabling real-time operation with a practical accuracy--efficiency trade-off.

\FloatBarrier
\section{Conclusion}
We have presented a monocular visual--inertial motion capture framework that advances portable human tracking from camera-frame estimation to world-grounded 3D pose and global trajectory recovery under moving-camera settings. Rather than combining heterogeneous visual and inertial streams through unstructured concatenation, our kinematics-enhanced graph network embeds anatomical skeletal topology and physical sensor placement into early cross-modal fusion and refines the representation with dense image context, sustaining accurate local poses under visual occlusion and inertial ambiguity. Furthermore, decoupling camera egomotion via camera angular velocity and enforcing foot-ground contact constraints yields coherent long-horizon trajectories without costly offline optimization. Extensive evaluations across TotalCapture, 3DPW, and EMDB demonstrate that our method achieves the lowest errors among all compared vision-only, inertial-only, and visual--inertial baselines in both local pose and global trajectory reconstruction.

Two main directions remain open for future work. First, our current framework focuses on single-person capture and does not yet address multi-person scenarios involving inter-person occlusion and visual--inertial identity association. Second, while our core multimodal network is lightweight, end-to-end throughput remains bounded by external visual front-ends such as CPU-based 2D keypoint detection. Accordingly, we plan to integrate faster GPU-accelerated front-ends and extend the framework to multi-person world-grounded motion capture.

\bibliographystyle{IEEEtran}
\newcommand{\BIBdecl}{%
  \raggedright
  \setlength{\itemsep}{0.5pt plus 0.3pt}%
  \setlength{\parsep}{0pt}%
}
{\small\linespread{1}\fontsize{9}{10}\selectfont\bibliography{main}}
\end{document}